\documentclass[letterpaper]{article} % DO NOT CHANGE THIS
\usepackage[preprint]{aaai2027}
\usepackage{marvosym}
\newcommand{\corrmark}{\textsuperscript{\Letter}}
\usepackage[hyphens]{url}  % DO NOT CHANGE THIS
\usepackage{graphicx} % DO NOT CHANGE THIS
\usepackage{natbib}  % DO NOT CHANGE THIS AND DO NOT ADD ANY OPTIONS TO IT
\usepackage{caption} % DO NOT CHANGE THIS AND DO NOT ADD ANY OPTIONS TO IT
\usepackage{algorithm}
\usepackage{algorithmic}
\usepackage{amsmath}
\usepackage{subcaption}
\usepackage{multirow}
\usepackage[most]{tcolorbox}

\definecolor{promptbg}{RGB}{248,248,248}
\definecolor{prompttitlebg}{RGB}{70,90,120}

\newtcolorbox{promptbox}[1]{
    colback=promptbg,
    colframe=prompttitlebg,
    coltitle=white,
    fonttitle=\bfseries,
    title=#1,
    boxrule=0.5pt,
    arc=3pt,
    left=6pt,
    right=6pt,
    top=6pt,
    bottom=6pt,
    toptitle=3pt,
    bottomtitle=3pt,
    breakable,
    pad at break=1mm,
    before upper={
        \parindent0pt
        \setlength{\parskip}{0.5em}
    }
}
\usepackage{newfloat}
\usepackage{listings}
\DeclareCaptionStyle{ruled}{labelfont=normalfont,labelsep=colon,strut=off} % DO NOT CHANGE THIS
\floatstyle{ruled}
\newfloat{listing}{tb}{lst}{}
\floatname{listing}{Listing}

\usepackage{booktabs}

\title{AAAI Press Formatting Instructions \\for Authors Using \LaTeX{} --- A Guide}
\author{
    Written by AAAI Press Staff\textsuperscript{\rm 1}\thanks{With help from the AAAI Publications Committee.}\\
    AAAI Style Contributions by Peter Patel Schneider,
    Sunil Issar,\\
    J. Scott Penberthy,
    George Ferguson,
    Hans Guesgen,
    Francisco Cruz\equalcontrib\corresponding,
    Marc Pujol-Gonzalez\equalcontrib\corresponding
}
\affiliations{
    \textsuperscript{\rm 1}Association for the Advancement of Artificial Intelligence\\
    1101 Pennsylvania Ave, NW Suite 300\\
    Washington, DC 20004 USA\\
    proceedings-questions@aaai.org
}

\title{GEC: Graph-Guided Evidence Chain for Zero-Shot 3D Understanding}
\author {
    Jiale He\textsuperscript{\rm 1}\equalcontrib,
    Jiawang Yang\textsuperscript{\rm 1}\equalcontrib,
    Feng Chen\textsuperscript{\rm 2}\protect\thanks{Project lead.}, 
    Ziqin Zhou\textsuperscript{\rm 2},
    Mingkui Tan\textsuperscript{\rm 3}, 
    Jinli Yang\textsuperscript{\rm 1}, 
    Yinjie Lei\textsuperscript{\rm 1}\corrmark
}
\affiliations {
    \textsuperscript{\rm 1} Sichuan University \\
    \textsuperscript{\rm 2} Adelaide University\\
    \textsuperscript{\rm 3} South China University of Technology\\
    yinjie@scu.edu.cn
}
\begin{document}

\maketitle
\begingroup
  \renewcommand{\thefootnote}{\protect\Letter}
  \footnotetext{Corresponding author.}
\endgroup

\begin{abstract}
Zero-shot 3D understanding aims to infer object attributes and spatial relations without task-specific training. A line of prior work frames the task as per-view matching against object cues extracted from the query. This yields isolated object-centric observations that may be individually relevant yet geometrically incompatible across relations, preventing them from jointly supporting all query relations. In this paper, we propose a \textbf{Graph-Guided Evidence Chain} (GEC) framework, reformulating query-aware view selection as compositional evidence grounding of inter-object relations. GEC first constructs a geometric view graph that indexes pairwise co-visible observations, thereby enabling relation-wise evidence routing. It then jointly composes the grounded evidence across relations into a spatially coherent chain that supports all query relations. Specifically, each graph node represents a query-relevant instance, while each edge indexes the views in which its endpoint instances are co-visible, thereby anchoring the graph topology in pairwise visual observations. Accordingly, for each query relation, graph routing aligns its arguments with instantiated node pairs to retrieve the corresponding edge-indexed views, which are then verified to form a candidate evidence set. Subsequently, evidence chain composition performs a joint search over all relation-wise candidate sets, enforcing consistent object identities across relations while favoring coherent view transitions. Finally, the resulting evidence chain serves as structured visual context for downstream reasoning. Extensive experiments on four benchmarks show that our method delivers substantial improvements over existing approaches, establishing new state-of-the-art results.
\end{abstract}

\begin{links}
    \link{Project Page}{https://yjw1805.github.io/GEC-Chain/}
\end{links}

\section{Introduction}
\label{sec:intro}
Recent advances in multimodal large language models (MLLMs)~\cite{chen2024lion,jain2024vcoder,chen2026sparsity} have enabled zero-shot 3D scene understanding from multi-view 2D observations without relying on 3D annotations, supporting applications such as robotic manipulation~\cite{huang2024rekep, wang2026policytrim}, autonomous driving~\cite{tian2024drivevlm}, and augmented reality~\cite{Kundu_2025}. Despite their strong semantic capabilities~\cite{li2024seed,liu2024mmbench}, MLLMs still struggle to infer 3D spatial structure across views due to viewpoint variation, occlusion, and geometric ambiguity. Selecting high-quality multi-view inputs therefore remains a key bottleneck in MLLM-based 3D understanding.

\begin{figure*}[tb]
  \centering
  \includegraphics[width=\textwidth,keepaspectratio]{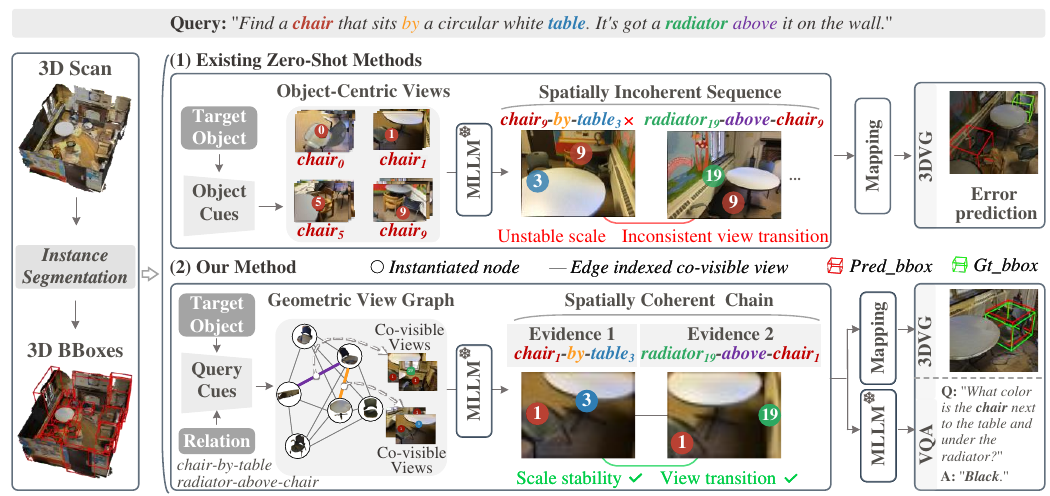}
  \caption{Comparison between existing methods and our proposed GEC framework. Existing methods retrieve object-centric views, which remain isolated and lack spatial coherence. In contrast, GEC yields a spatially coherent evidence chain that supports all relations in the query, enabling complex 3D reasoning.
  }
  \label{fig:example1}
\end{figure*}

To address this issue, previous work formulates it as query-aware view selection~\cite{zhang2024agent3d,li2025seeground}, retrieving object-centric views by matching individual observations against object cues extracted from the query. For example, VLM-Grounder detects the target object in each view and stitches the selected views into a grid for localization \cite{xu2024vlm}, while SeqVLM projects target-labeled 3D object proposals into images and concatenates the resulting views into a sequence for reasoning~\cite{lin2025seqvlm}. Despite their effectiveness in object localization, these independently selected views remain isolated. As shown in the top of Figure~\ref{fig:example1}, the resulting object-centric views may be individually relevant yet fail to form a geometrically compatible set across relations, limiting their ability to reliably support the query as a whole.

In this paper, we introduce a Graph-Guided Evidence Chain (GEC) framework, reformulating query-aware view selection as compositional evidence grounding of inter-object relations. Unlike 3D scene graphs~\cite{wald2020learning,koch2024open3dsg}, which represent scene structure through edges encoding semantic relations between objects, our geometric view graph serves as a visual evidence carrier, with its edges indexing pairwise co-visible observations. Building on this graph, GEC jointly composes relation-wise grounded evidence into a spatially coherent chain that supports all query relations. As illustrated at the bottom of Figure~\ref{fig:example1}, GEC first constructs the graph whose nodes represent relevant instances and edges index the views in which their endpoint instances are co-visible. For each query relation, graph routing aligns its arguments with instantiated node pairs and retrieves the associated edge-indexed views. These views then undergo MLLM-based relation verification, with those supporting the relation retained as a candidate evidence set. Subsequently, evidence chain composition performs a joint search over all relation-wise candidate sets, selecting one grounded evidence view from each set under an identity constraint. This constraint requires every object recurring across relations to be grounded to the same instance. Feasible chains are further prioritized based on the instance-level projected-scale stability and camera-pose consistency across linked evidence views, thereby promoting spatial coherence in the retained evidence.

In summary, our main contributions are as follows:
\begin{itemize}
\item We propose a Graph-Guided Evidence Chain framework that recasts query-aware view selection as compositional evidence grounding of fine-grained inter-object relations. 
\item We design a geometric view graph whose edges index pairwise co-visible observations to support relation-wise routing of visual evidence, and propose a constraint-aware joint composition method that constructs a spatially coherent evidence chain supporting all query relations.
\item Experiments on four benchmarks show that our approach consistently delivers state-of-the-art zero-shot results, yielding substantial improvements over prior methods.
\end{itemize}

\section{Related Work}
\subsection{Zero-Shot 3D Understanding}
Recent advances in LLMs and MLLMs have enabled zero-shot 3D understanding without task-specific training. Early zero-shot 3DVG methods reason through explicit symbolic representations of objects and relations. ZSVG3D~\cite{yuan2024visual} uses an LLM to generate executable programs of modular 3D operations, while CSVG~\cite{yuan2024solving} formulates grounding as a constraint satisfaction problem over object hypotheses and spatial relations. Subsequent methods expose 3D scenes as 2D observations for MLLM reasoning. VLM-Grounder~\cite{xu2024vlm} dynamically stitches multi-view images and iteratively refines target localization, SeeGround~\cite{li2025seeground} combines query-aligned renderings with spatial descriptions, and SeqVLM~\cite{lin2025seqvlm} projects candidate proposals into multi-view sequences. Despite their strong performance, these methods select or organize views around target candidates, without explicitly conditioning view selection on individual relations. Consequently, the resulting observations may not jointly support all relations in a compositional query.

\subsection{3D Scene Graph}
3D scene graphs ground objects and their relations in reconstructed geometry, providing structured semantic representations of 3D environments~\cite{armeni20193d,wald2020learning}. Recent work extends this paradigm to open-vocabulary settings. Open3DSG~\cite{koch2024open3dsg} co-embeds 3D graph features with 2D vision-language representations and uses a grounded LLM to predict open-set relations, while ConceptGraphs~\cite{gu2024conceptgraphs} associates 2D foundation-model outputs across views to construct open-vocabulary graphs for perception and planning. These methods represent scene semantics through relation-bearing edges. In contrast, our geometric view graph uses predicate-free edges to index co-visible observations, serving as an evidence carrier for relation-wise routing rather than a semantic representation of scene structure.

\subsection{Visual Evidence Grounding}
Recent work increasingly grounds multimodal reasoning in explicit visual evidence. Visual CoT~\cite{Shao2024VisualCA} supervises intermediate reasoning with box-annotated regions, while Argus~\cite{man2025argus} predicts relevant regions as visual CoT signals and re-engages their features during reasoning. GCoT~\cite{xia2025bootstrapping} bootstraps box-grounded CoT traces for data-efficient adaptation. Beyond single images, VITED~\cite{Lu_2025_CVPR} learns chains of temporal evidence spans for multi-step reasoning in long-form videos. These methods link reasoning to localized image regions or temporal spans. In contrast, we pursue compositional evidence grounding by organizing relation-wise observations into a structured chain that jointly reconciles object identities and view transitions across the full query.

\section{Methodology}
The Graph-Guided Evidence Chain framework operationalizes compositional evidence grounding at two levels. At the relation level, routing over a geometric view graph retrieves edge-indexed observations, which are verified to form relation-wise candidate evidence sets. At the query level, evidence chain composition enforces consistent identities for recurring objects across relations and favors coherent view transitions. The resulting spatially coherent chain jointly supports all query relations and is used to derive task-specific outputs for downstream 3D reasoning.

\begin{figure*}[t]
  \centering
  \includegraphics[width=\textwidth,keepaspectratio]{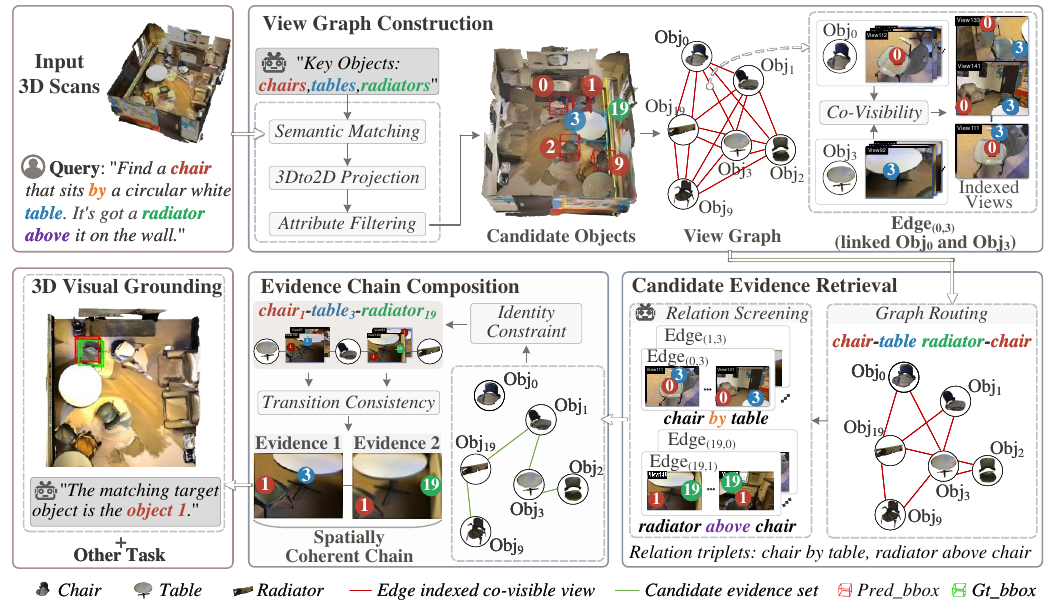}
  \caption{Overview of the GEC framework. A geometric view graph supports relation-wise routing and verification of edge-indexed co-visible observations, producing evidence candidates. These candidates are jointly composed under identity and view-transition constraints into a spatially coherent evidence chain for downstream 3D reasoning.}
  \label{fig:example2}
\end{figure*}

\subsection{Overview}
As illustrated in Figure~\ref{fig:example2}, given a set of 2D input views $\mathcal{V}$ and a textual query $Q$, we first parse $Q$ into a set of object specifications $\mathcal{O}$ and a relation sequence $\mathcal{R} =\left. (r_1,r_2,\ldots,r_T \right.)$. The resulting object specifications guide the construction of a geometric view graph $\mathcal{G} \,\,=\,\,\left( \mathcal{N} ,\mathcal{E} \right)$, where each node $n_i\in \mathcal{N}$ represents a query-relevant instance. Each edge $e_{ij}\in \mathcal{E}$ indexes a compact set of views $\mathcal{V}_{ij}$ in which its endpoint instances are co-visible, anchoring the graph topology in pairwise visual observations.

For each relation $r_t$, we align its object arguments with the instantiated nodes, and perform relation-conditioned routing over $\mathcal{G}$ to retrieve the corresponding edge-indexed views. These views undergo MLLM-based relation verification in parallel, yielding a candidate evidence view set $\mathcal{P}_t$. After processing all relations, we jointly select one candidate view from each $\mathcal{P}_t$ to form a candidate evidence chain, under the constraint that each object recurring across relations is grounded to the same instance. Feasible chains sharing the same grounded instance sequence across all query relations are grouped together, and ranked within each group according to instance-level projected-scale stability and camera-pose consistency across linked views. The highest-scoring chain from each group is retained to form $\widehat{\mathcal{C}}$, which provides query-complete, spatially coherent visual evidence for downstream 3D reasoning.

\subsection{View Graph Construction}
\label{sec:view_graph}
To provide explicit evidence carriers for inter-object relations, we construct a view graph $\mathcal{G}$. As shown in Figure~\ref{fig:example2}, the construction proceeds in two steps: node instantiation and edge connection.

\noindent\textbf{Node Instantiation.} For each $o_k \in \mathcal{O}$, comprising a unique object label $l_k$ and an attribute $a_k$, we retrieve 3D instance proposals $\mathcal{S}(l_k)$ from an off-the-shelf object layout~\cite{li2025seeground,yuan2024visual} by matching $l_k$ against the layout labels.  

Each proposal $s$ is projected into input views $\mathcal{V}$, and the view $v_s$ with the largest valid projected bounding-box area is selected as its identity anchor. We retain the proposal as an instantiated node only if an MLLM verifies that the anchored instance satisfies $a_k$:
\begin{equation}
    \mathcal{N} _k=\bigl\{ n_s \bigr| s\in \mathcal{S} (\ell _k),\operatorname{AttVer}\bigl( v_s,a_k \bigr) =1\bigl\}, 
\end{equation}
where $\mathcal{N} _k$ is the node set associated with $o_k$, and $\operatorname{AttVer}\left( \cdot \right)$ is an MLLM-based attribute verifier operator.

\noindent\textbf{Edge Connection.} For each pair of instantiated nodes $n_i,n_j\in \mathcal{N}$, we collect the raw co-visible view set in which both projected bounding boxes are valid:
\begin{equation}
\begin{aligned}
\mathcal{V}_{ij}^{raw} =
\{\, v \in \mathcal{V} \mid&
\operatorname{Val}(B(n_i,v)) = 1 \\
&{}\land \operatorname{Val}(B(n_j,v)) = 1
\,\},
\end{aligned}
\end{equation}
where $B(n_i,v)$ denotes the bounding box of $n_i$ projected onto view $v$, and $\operatorname{Val}\left( \cdot \right)$ returns 1 iff the box is non-empty and lies within the image bounds. 

To reduce redundant observations while preserving viewpoint diversity, we apply DBSCAN~\cite{ester1996dbscan} to ${\mathcal{V}} _{ij}^{raw}$ and retain one representative view from each cluster. This diversity increases the chance that a relation obscured in one view is discernible in another. The resulting view set $\mathcal{V}_{ij}$ is then indexed to $e_{ij}$. For node pairs without a direct edge, the graph additionally provides multi-hop connectivity, as further analyzed in Appendix.

\subsection{Candidate Evidence Retrieval}
\label{sec:candidate_screening}
By organizing query-relevant observations as edge-indexed view sets, the view graph grounds candidate relation evidence in co-visible instance pairs. As shown in Figure~\ref{fig:example2}, we perform relation-conditioned edge retrieval on the view graph, followed by argument-aware relation verification, to obtain relation-wise candidate evidence sets. 

For each relation $r_t$, we denote its subject and object specifications as $(o_{\mathrm{sub}}^{t},o_{\mathrm{obj}}^{t})$. The two object specifications are matched to the instantiated nodes, and the resulting ordered node pairs identify a relation-specific edge set $\mathcal{E}_t$. For each $e_{ij}\in \mathcal{E} _t$, an indexed view $v\in \mathcal{V} _{ij}$, together with its ordered endpoint instances, forms a grounded unit
\begin{equation}
    h_{ij}^{\left( t \right)}\left( v \right)
    =
    \left(
    v,
    n_{i}^{\mathrm{sub}},
    n_{j}^{\mathrm{obj}}
    \right),
\end{equation}
where $n_{i}^{\mathrm{sub}}$ and $n_{j}^{\mathrm{obj}}$ denote the instances assigned to the subject and object roles, respectively.

Co-visibility ensures that both instances are observable, but does not guarantee that their relation is visually discernible. We therefore construct a visual prompt in which their projected 2D boxes are explicitly marked with subject- and object-specific cues. Conditioned on these grounded arguments, the MLLM-based relation verifier assesses whether the view provides sufficient visual evidence for $r_t$:
\begin{equation}
    d_{ij}^{(t)}(v)
    =
    \mathrm{RelVer}\bigl(
    r_t,
    n_{i}^{\mathrm{sub}},
    n_{j}^{\mathrm{obj}},
    v
    \bigr)
    \in \{0,1\}.
\end{equation}

For each relation, all grounded evidence units are verified in parallel. The positively verified units form the candidate evidence set
\begin{equation}
    \mathcal{P} _t=\left\{ h_{ij}^{(t)}(v)\bigl| \,\,e_{ij}\in \mathcal{E} _t,v\in \mathcal{V} _{ij},d_{ij}^{(t)}(v)=1 \right.\} .
\end{equation}

Unlike a set of isolated views, $\mathcal{P} _t$ preserves the ordered instance identities and semantic roles required for subsequent cross-relation evidence chain composition.

\subsection{Evidence Chain Composition}
\label{sec:chain_composition}
Rather than selecting evidence for each relation independently, we jointly compose one grounded evidence view from each relation-wise candidate set into a spatially coherent evidence chain. As shown in Figure~\ref{fig:example2}, this composition enforces an object-identity constraint on recurring query objects and scores feasible chains based on transition consistency across linked evidence views.

Given the candidate evidence sets $\{\mathcal{P}_t\}_{t=1}^{T}$ produced for $T$ relations, their Cartesian product defines the joint search space $\mathcal{A}=\mathcal{P}_1 \times \mathcal{P}_2 \times \cdots \times \mathcal{P}_T$. A candidate evidence chain is denoted by $\mathcal{C}=(h^{(1)},\ldots,h^{(T)})\in\mathcal{A}$. Each selected unit is represented as $h^{(t)}=(v_t,n_{\mathrm{sub}}^{t},n_{\mathrm{obj}}^{t})\in\mathcal{P}_t$.

We define the object identity constraint over the entire candidate chain. Specifically, $\Phi_{\mathrm{obj}}(\mathcal{C})=1$ if the same object specification appearing in two different relations is grounded to the same instance:
\begin{equation}
o_{u}^{t}=o_{u'}^{t'}
\ \Longrightarrow\
n_{u}^{t}=n_{u'}^{t'},
\quad
u,u'\in\{\mathrm{sub},\mathrm{obj}\}.
\end{equation}

We collect all feasible chains $\mathcal{F}$ that satisfy the identity constraint. For each feasible chain, we evaluate transition consistency using two scores. First, the scale-consistency score $g_{\mathrm{sc}}$ measures whether the grounded instance of a recurring object specification maintains a stable projected scale across two selected views:
\begin{equation}
g_{\mathrm{sc}}(v_t,v_{t'};o)=
\exp\!\left(
-\left|
\log
\frac{\operatorname{Area}(B(n_o,v_t))+\epsilon}
{\operatorname{Area}(B(n_o,v_{t'}))+\epsilon}
\right|
\right),
\end{equation}
where $o$ denotes a recurring object specification, $n_o$ is its identity-consistent 3D instance, $\operatorname{Area}(\cdot)$ denotes the projected 2D box area of $n_o$ in view $v$, and $\epsilon$ is a small positive constant for numerical stability.

Second, the pose-smoothness score $g_{\mathrm{po}}$ encourages smooth transitions between selected views by penalizing large camera changes:
\begin{equation}
g_{\mathrm{po}}(v_t,v_{t'})
=
\exp\!\left(
-\frac{\Delta_{\mathrm{dis}}(v_t,v_{t'})}{\tau_d}
-\frac{\Delta_{\mathrm{rot}}(v_t,v_{t'})}{\tau_{\theta}}
\right),
\end{equation}
where $\Delta_{\mathrm{dis}}$ and $\Delta_{\mathrm{rot}}$ denote the camera-center distance and relative rotation angle, respectively. $\tau_d$ and $\tau_{\theta}$ are scaling hyperparameters. 

For each feasible chain $\mathcal{C}\in\mathcal{F}$, we compute its transition-consistency score:
\begin{equation}
S(\mathcal{C})
=
\sum_{(t,t',o)\in \mathcal{M}(\mathcal{C})}
\left[
g_{\mathrm{sc}}(v_t,v_{t'};o)
+
g_{\mathrm{po}}(v_t,v_{t'})
\right],
\end{equation}
where $\mathcal{M}(\mathcal{C})$ denotes the set of matched tuples $(t,t',o)$ such that views $v_t$ and $v_{t'}$ share the same identity-consistent object specification $o$.

After scoring all feasible chains in $\mathcal{F}$, we represent the grounded instance sequence of a chain $\mathcal{C}\in\mathcal{F}$ as
\begin{equation}
\mathcal{I}(\mathcal{C})
=
\left[
\left(n_{\mathrm{sub}}^{t},n_{\mathrm{obj}}^{t}\right)
\right]_{t=1}^{T}.
\end{equation}

Chains with identical grounded instance sequences are assigned
to the same grounding path group. Let $\mathcal{H}$ denote the
resulting collection of path groups, where each group is defined
as
\begin{equation}
\mathcal{H}_p
=
\left\{
\mathcal{C}\in\mathcal{F}
\;\middle|\;
\mathcal{I}(\mathcal{C})=\mathbf{i}_p
\right\},
\end{equation}
where $\mathbf{i}_p$ denotes the grounded instance sequence
shared by all chains in $\mathcal{H}_p$.

For each grounding path group, we retain the evidence chain
with the highest score:
\begin{equation}
\widehat{\mathcal{C}}
=
\left\{
\arg\max_{\mathcal{C}\in\mathcal{H}_p}
S(\mathcal{C})
\;\middle|\;
\mathcal{H}_p\in\mathcal{H}
\right\}.
\end{equation}

It yields one representative evidence chain for each grounded instance path. For single-output tasks, $\widehat{\mathcal{C}}$ typically contains one chain; when multiple candidates remain, the MLLM selects the final chain conditioned on the query $Q$. For multi-target localization, all representative chains are retained. The resulting chain or chain set is then converted into task-specific outputs: visual grounding maps the retained target assignments to 3D proposals, while question answering uses the selected evidence views to generate answers.

\section{Experiments}
\label{sec:experiment}

\subsection{Experimental Setup}
\noindent \textbf{Benchmarks.}
Our zero-shot framework is evaluated across four benchmarks built upon ScanNet~\cite{dai2017scannet}, a foundational dataset comprising 1,513 annotated 3D indoor scenes. For 3D visual grounding, ScanRefer~\cite{chen2020scanrefer} tests single-target localization, whereas Multi3DRefer~\cite{zhang2023multi3drefer} introduces complex multi-target ambiguities. Furthermore, spatial reasoning and open-ended question answering capabilities are assessed via ScanQA~\cite{azuma2022scanqa} and SQA3D~\cite{ma2022sqa3d}. 

\noindent\textbf{Metrics.}
Grounding performance on ScanRefer is evaluated using Acc@0.25 and Acc@0.5 across the Unique, Multiple, and Overall subsets. For Multi3DRefer, we report F1@0.25 and F1@0.5 on the ALL split. On ScanQA, we report CIDEr~\cite{vedantam2015cider} and Exact Match (EM), while SQA3D is evaluated using Overall EM. Complete results with additional metrics and data splits are provided in the Appendix.

\noindent\textbf{Implementation Details.}
Qwen3-VL-32B~\cite{bai2025qwen3} is employed as the unified MLLM for query parsing, attribute verification, relation verification, candidate-chain selection, and answer generation,
without task-specific fine-tuning. 3D instance proposals are obtained using Mask3D~\cite{schult2023mask3d}, following prior work~\cite{li2025seeground,lin2025seqvlm}.
For co-visible view clustering, DBSCAN is configured with a neighborhood radius of
$\varepsilon_{\mathrm{db}}=0.8$ and $\mathrm{min\_samples}=1$. The numerical-stability constant in the scale-consistency score is set to $\epsilon=10^{-5}$, while the pose-consistency scale parameters are set to $\tau_d=1.0$ and $\tau_\theta=\pi/4$. Prompt templates, inference settings, and additional implementation details are provided in the Appendix.

\begin{figure}[tb]
  \centering
  \includegraphics[width=\columnwidth]{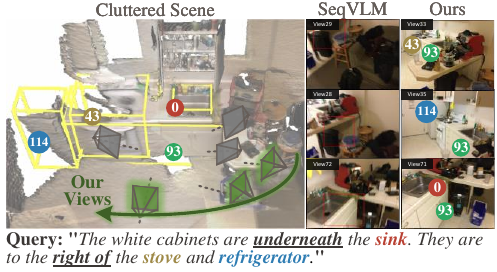}
  \caption{Qualitative comparison between SeqVLM (left) and GEC (right) in a cluttered scene.}
  \label{fig:example4}
\end{figure}

\subsection{Quantitative Results}
\begin{table*}[tb]  
  \centering
  \begin{tabular*}{\linewidth}{@{\extracolsep{\fill}} lc cccccc @{}}
    \toprule
    \multirow{2}{*}{Method} & \multirow{2}{*}{Supervision} & \multicolumn{2}{c}{Unique} & \multicolumn{2}{c}{Multiple} & \multicolumn{2}{c}{Overall} \\
    \cmidrule(lr){3-4} \cmidrule(lr){5-6} \cmidrule(lr){7-8}
     & & @0.25 & @0.5 & @0.25 & @0.5 & @0.25 & @0.5 \\
    \midrule
    ScanRefer~\cite{chen2020scanrefer} & Fully & 67.6 & 46.2 & 32.1 & 21.3 & 39.0 & 26.1 \\
    Chat-Scene~\cite{huang2024chat} & Fully & 89.6 & 82.5 & 47.8 & 42.9 & 55.5 & 50.2 \\
    Video-3D-LLM~\cite{zheng2025video} & Fully & 88.0 & 78.3 & 50.9 & 45.3 & 58.1 & 51.7 \\
    Ross3D~\cite{wang2025ross3d} & Fully & 87.2 & 77.4 & 54.8 & 48.9 & 61.1 & 54.4 \\
    \midrule
    OpenScene~\cite{peng2023openscene} & Zero-Shot & 20.1 & 13.1 & 11.1 & 4.4 & 13.2 & 6.5 \\
    ZSVG3D~\cite{yuan2024visual} & Zero-Shot & 63.8 & 58.4 & 27.7 & 24.6 & 36.4 & 32.7 \\
    VLM-Grounder~\cite{xu2024vlm} & Zero-Shot & 66.0 & 29.8 & 48.3 & 33.5 & 51.6 & 32.8 \\
    SeeGround~\cite{li2025seeground} & Zero-Shot & 75.7 & 68.9 & 34.0 & 30.0 & 44.1 & 39.4 \\
    SeqVLM~\cite{lin2025seqvlm} & Zero-Shot & 77.3 & 72.7 & 47.8 & 41.3 & 55.6 & 49.6 \\
    SPAZER~\cite{jin2025spazer} & Zero-Shot & 80.9 & 72.3 & 51.7 & 43.4 & 57.2 & 48.8 \\
    \textbf{GEC (Ours)} & Zero-Shot & \textbf{83.7} & \textbf{76.9} & \textbf{53.1} & \textbf{47.3} & \textbf{59.1} & \textbf{53.2} \\
    \bottomrule
  \end{tabular*}
  \caption{Quantitative comparison results on the ScanRefer validation set.}
  \label{tab:my_comparison}
\end{table*}

\noindent \textbf{ScanRefer.}
GEC establishes a new zero-shot state-of-the-art for 3D visual grounding, exceeding SPAZER by 2.8 and 4.6 percentage points in Acc@0.25 and Acc@0.5, respectively, on the Unique subset. On the more challenging Multiple subset, GEC achieves 53.1\% Acc@0.25. GEC further obtains 59.1\% Overall Acc@0.25, narrowing the gap with the
fully supervised Ross3D to 2.0 percentage points.

\begin{table}[tb]
  \centering

  \normalsize
  \setlength{\tabcolsep}{1.2pt}
  \renewcommand{\arraystretch}{1.03}

  \begin{tabular*}{\columnwidth}{
    @{\extracolsep{\fill}}
    lccccc
    @{}
  }
    \toprule
    \multirow{2}{*}{Method}
    & \multicolumn{2}{c}{Multi3DRefer}
    & \multicolumn{2}{c}{ScanQA}
    & SQA3D \\
    \cmidrule(lr){2-3}
    \cmidrule(lr){4-5}
    \cmidrule(lr){6-6}
    & F1@0.25 & F1@0.5
    & CIDEr & EM
    & EM \\
    \midrule

    \multicolumn{6}{l}{\textit{Fully Supervised}} \\

    M3DRef-CLIP
    & 42.8 & 38.4 & -- & -- & -- \\

    ScanQA
    & -- & -- & 64.9 & 21.1 & -- \\

    SQA3D
    & -- & -- & -- & -- & 46.6 \\

    Chat-Scene
    & 57.1 & 52.4 & 87.7 & 21.6 & 54.6 \\

    Video-3D-LLM
    & 58.0 & 52.7 & 102.1 & 30.1 & 58.6 \\

    Ross3D
    & 59.6 & 54.3
    & \textbf{107.0} & \textbf{30.8}
    & \textbf{63.0} \\

    3DRS
    & \textbf{60.4} & \textbf{54.9}
    & 104.8 & 30.3 & 60.6 \\

    \midrule
    \multicolumn{6}{l}{\textit{Zero-Shot}} \\

    Agent3D-Zero
    & -- & -- & 71.8 & 17.5 & -- \\

    SpatialPrompting
    & -- & -- & 87.7 & 27.3 & 52.7 \\

    \textbf{GEC (Ours)}
    & \textbf{57.0} & \textbf{52.5}
    & \textbf{98.3} & \textbf{29.6}
    & \textbf{55.9} \\

    \bottomrule
  \end{tabular*}
  \caption{Quantitative comparison on Multi3DRefer (ALL),
  ScanQA, and SQA3D (Overall).}
  \label{tab:unified_results}
\end{table}

\noindent\textbf{Multi3DRefer.}
We compare GEC with the fully supervised M3DRef-CLIP~\cite{zhang2023multi3drefer}, Chat-Scene,
Video-3D-LLM, Ross3D, and 3DRS~\cite{huang2025mllms}. On the ALL split, GEC achieves F1@0.25 and F1@0.5 scores of 57.0\% and 52.5\%, respectively, remaining competitive with fully supervised approaches while requiring no task-specific training.

\noindent\textbf{ScanQA.}
On ScanQA, GEC is evaluated against the original benchmark baseline, the fully supervised Chat-Scene, Video-3D-LLM, Ross3D, and 3DRS, and the zero-shot Agent3D Zero~\cite{zhang2024agent3d} and SpatialPrompting~\cite{taguchi2025spatialprompting}. GEC achieves a CIDEr score of 98.3 and an EM score of 29.6\%, outperforming SpatialPrompting by 10.6 CIDEr points while approaching the 30.1\% EM achieved by the fully supervised Video-3D-LLM.

\noindent\textbf{SQA3D.}
For SQA3D, the evaluated baselines include the original benchmark model, the fully supervised Chat-Scene, Video-3D-LLM, Ross3D, and 3DRS, and the zero-shot SpatialPrompting. GEC obtains an Overall EM of 55.9\%, exceeding SpatialPrompting by 3.2 percentage points.

\begin{table}[tb]
  \centering

  \setlength{\tabcolsep}{4pt}
  \renewcommand{\arraystretch}{1.05}

  \resizebox{\linewidth}{!}{
  \begin{tabular}{lccc}
    \toprule
    Method & Stage & Time (s) & Tokens \\
    \midrule

    \multirow{5}{*}{GEC}
    & Node Instantiation
    & 5.2
    & -- \\

    & Graph Construction \& Routing
    & 1.1
    & -- \\

    & Relation-wise MLLM Screening
    & 25.5
    & -- \\

    & Chain Composition
    & 0.8
    & -- \\

    & Total
    & 32.6
    & 5.9k \\

    \midrule

    SeqVLM
    & Total
    & 42.1$^\ast$
    & 7.5k \\

    \bottomrule
  \end{tabular}
  }
  \caption{Average efficiency statistics per query on ScanRefer.
  Tokens denote the total token count reported by the inference
  framework. $^\ast$ indicates our reproduced result.}
  \label{tab:time_tokens}
\end{table}

\noindent\textbf{Inference Efficiency.}
Large models incur substantial computational costs~\cite{ZhuangTZLGWHZ18}. As shown in Table~\ref{tab:time_tokens}, both methods are evaluated using the same hardware, inference environment, and MLLM. On ScanRefer, GEC requires an average of 32.6 seconds and 5.9k tokens per query, whereas our reproduced SeqVLM baseline requires 42.1 seconds and 7.5k tokens. GEC therefore reduces inference time by 22.6\% and total token usage by 21.3\%.

\subsection{Qualitative Results}
Figure~\ref{fig:example4} compares SeqVLM and GEC in a cluttered kitchen scene. SeqVLM selects object-centric views independently. Although individual views may contain relevant object cues, the spatial information implied by different views can be fragmented or mutually incompatible, preventing them from jointly supporting the complete relational description. GEC instead grounds each relation in edge-indexed views where the corresponding instance pair is co-visible, providing direct visual support for relation verification. It then jointly composes these relation-wise observations while preserving consistent identities for entities shared across relations and favoring coherent cross-view transitions. Consequently, the selected observations not only capture relevant objects individually but also collectively form a spatially coherent context that supports the query as a whole. This coherent context helps distinguish the target from surrounding distractors, enabling more reliable localization amid visual clutter.

\begin{figure}[tb]
    \centering

    \begin{subfigure}[b]{0.48\linewidth}
        \centering
        \includegraphics[width=\linewidth]{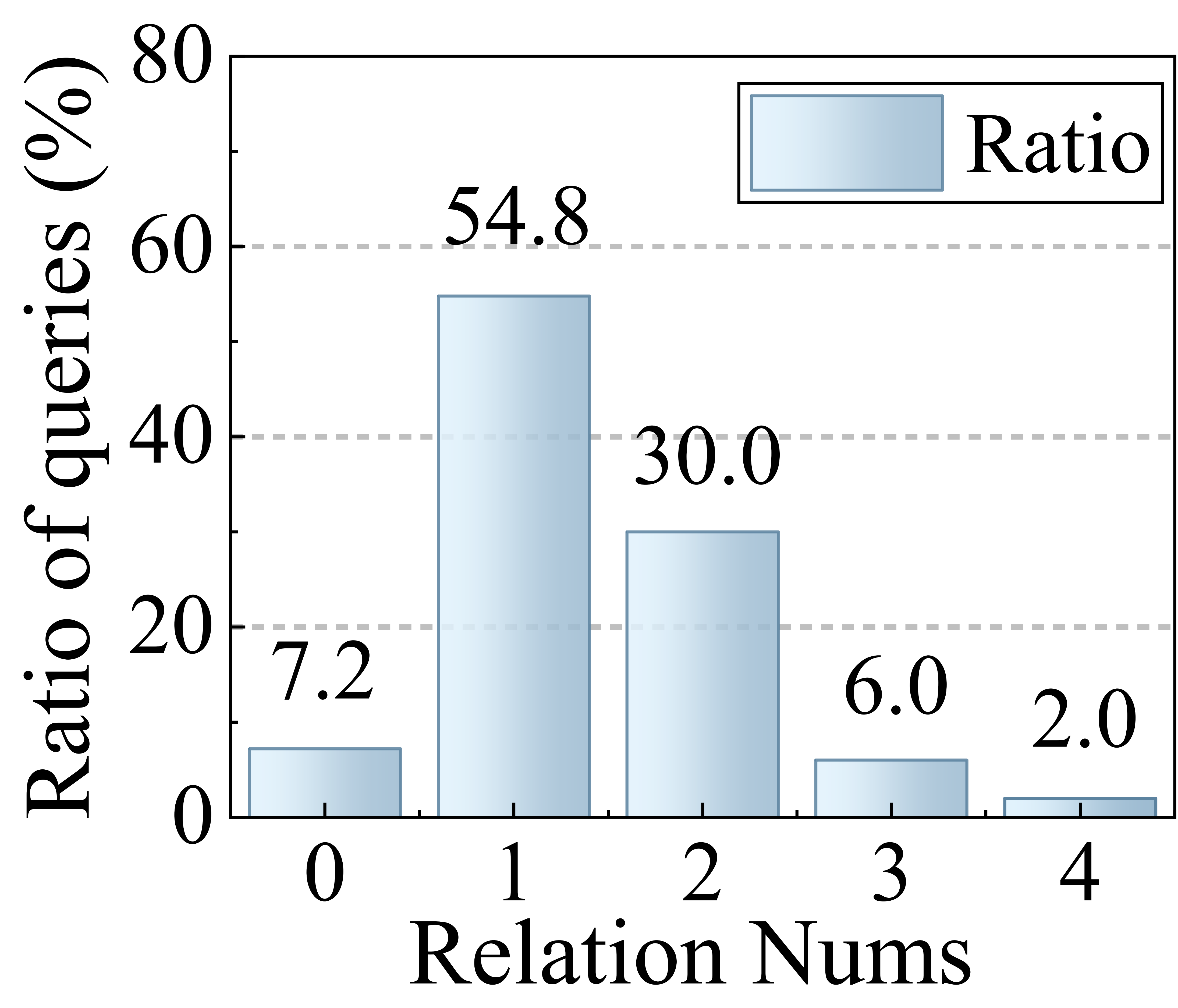}
        \caption{Query distribution across relation counts}
        \label{fig:dis_1}
    \end{subfigure}
    \hfill
    % \medskip
    \begin{subfigure}[b]{0.48\linewidth}
        \centering
        \includegraphics[width=\linewidth]{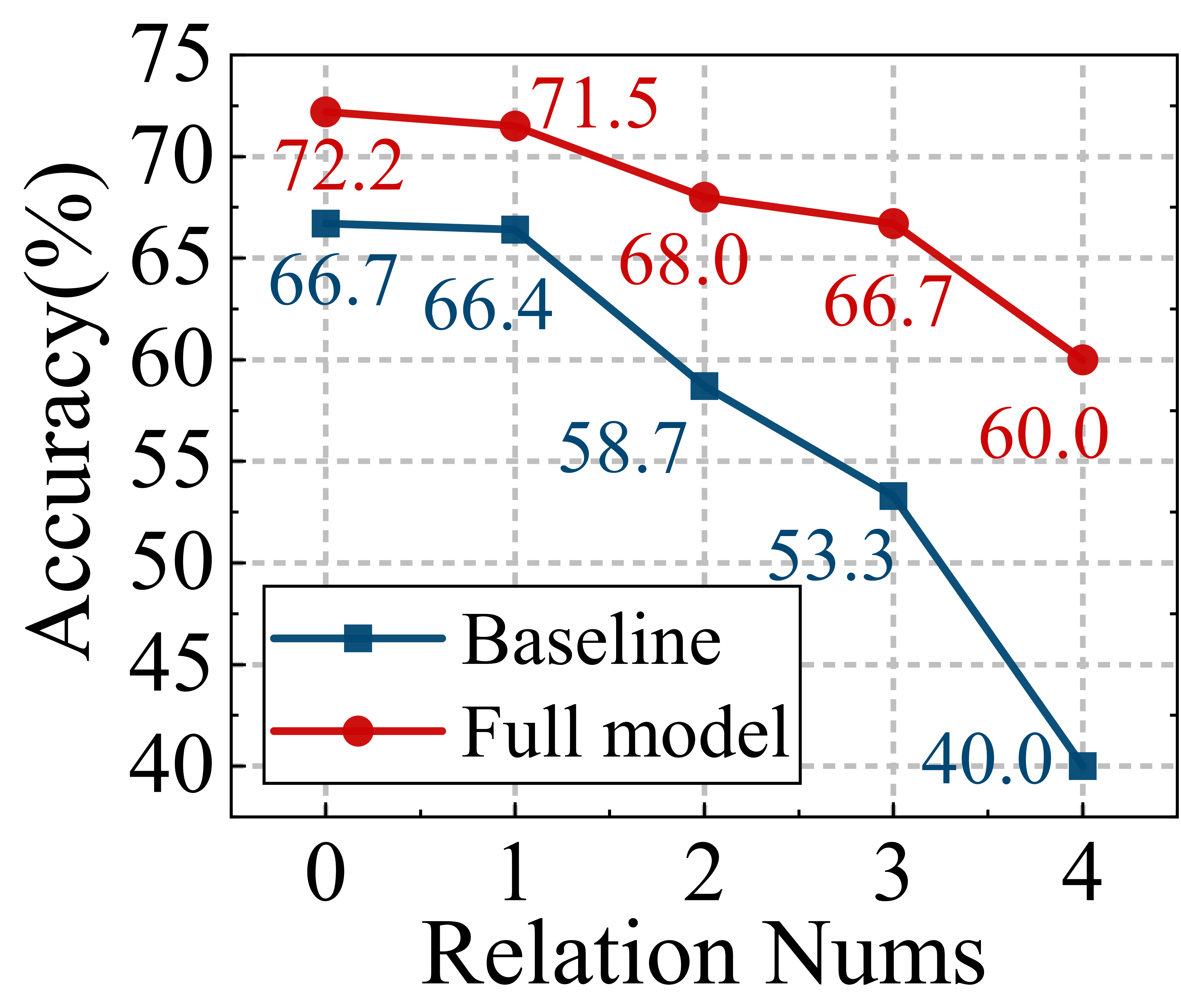}
        \caption{Performance across relation counts}
        \label{fig:dis_2}
    \end{subfigure}

    \caption{Robustness in complex compositional reasoning.
    On a randomly sampled subset of 250 ScanRefer queries, GEC remains comparatively stable as the number of spatial relations increases, whereas the object-centric baseline without the view graph degrades rapidly on multi-relation queries. Results are reported using
    Overall Acc@0.25.}
    \label{fig:example5}
\end{figure}

\begin{table}[tb]
  \centering

  \normalsize
  \renewcommand{\arraystretch}{1.05}

  \begin{tabular*}{\columnwidth}{
    @{\extracolsep{\fill}}
    lcccc
    @{}
  }
    \toprule
    Variant & B1 & B2 & B3 & B4 \\
    \midrule

    \textbf{Full Model}
    & \textbf{59.1}
    & \textbf{57.0}
    & \textbf{98.3}
    & \textbf{55.9} \\

    w/o View Graph
    & 54.8
    & 54.1
    & 84.5
    & 47.8 \\

    w/o Co-visible Views
    & 55.5
    & 55.1
    & 92.6
    & 50.9 \\

    w/o Transition Consistency
    & 58.8
    & --
    & 96.5
    & 54.3 \\

    \bottomrule
  \end{tabular*}
  \caption{
    Ablation study of key components in our framework.
    B1: ScanRefer;
    B2: Multi3DRefer;
    B3: ScanQA;
    B4: SQA3D.
    ``--'' indicates that transition consistency does not alter
the corresponding multi-target grounding outputs.
  }
  \label{tab:ablation}
\end{table}

\subsection{Ablation Study}

\begin{table}[htbp]
  \centering

  \begin{tabular}{lcc}
    \toprule
    Core MLLM & GEC &  Baseline  \\
    \midrule
    Qwen3-VL-32B~\cite{bai2025qwen3}
    & \textbf{98.3} & \textbf{84.5} \\
    Qwen3-VL-8B~\cite{bai2025qwen3}
    & 85.0 & 65.9 \\
    LLaVA-OV-7B~\cite{li2024llava}
    & 67.2 & 55.7 \\
    \bottomrule
  \end{tabular}

  \caption{Performance comparison using diverse core MLLMs on ScanQA.
CIDEr is reported. The object-centric baseline corresponds to
the variant without the view graph, with all other components
and inference settings kept unchanged.}
  \label{tab:mllm_comparison}
\end{table}

We analyze the contribution of each component in our framework. We report Overall Acc@0.25 for ScanRefer, ALL F1@0.25 for Multi3DRefer, CIDEr for ScanQA, and Overall EM for SQA3D. The results are summarized in Table~\ref{tab:ablation}.

\noindent \textbf{Effectiveness of View Graph.}
Removing the view graph and using the object-centric baseline reduces ScanQA CIDEr from 98.3 to 84.5, a drop of 13.8 points. This substantial degradation suggests that isolated object-centric observations are less effective at supporting inter-object reasoning across multiple views. The view graph provides relation-aligned evidence that better supports question answering.

\noindent\textbf{Effectiveness of Co-Visible Views.}
Replacing co-visible view retrieval with Cartesian products
of independently selected views lowers ScanRefer Overall Acc@0.25 from 59.1\% to 55.5\%, a drop of 3.6 points.  This result shows that independently selected observations are less effective at capturing fine-grained spatial relations, demonstrating the importance of explicit co-visibility modeling.

\noindent\textbf{Effectiveness of Transition Consistency.}
Removing transition consistency reduces ScanRefer Overall
Acc@0.25 from 59.1\% to 58.8\%, ScanQA CIDEr to 96.5,
and SQA3D Overall EM to 54.3. Transition consistency does
not change the set of grounded instance paths, but determines
the representative evidence chain retained within each path.
Its limited impact on ScanRefer therefore mainly arises in the
rare cases where multiple path-wise candidates require further
MLLM-based selection. For Multi3DRefer, all path-wise
candidates are retained, so the final grounding outputs remain
unchanged.

\noindent\textbf{Influence of Core MLLMs.} 
As shown in Table~\ref{tab:mllm_comparison}, stronger MLLMs
generally improve the performance of both GEC and the
object-centric baseline. More importantly, GEC consistently
outperforms the corresponding baseline across all three MLLMs,
with CIDEr gains of 13.8, 19.1, and 11.5, respectively.
Notably, GEC with Qwen3-VL-8B achieves a CIDEr score of
85.0, slightly surpassing the 32B-based object-centric baseline
at 84.5. These results indicate that structured evidence
organization remains effective across different MLLM capacities
and can partially compensate for reduced model scale.

\subsection{Discussion}
\noindent\textbf{Robustness to Increasing Compositional Complexity.}
As shown in Figure~\ref{fig:example5}, the variant without the view graph becomes increasingly unreliable as the number of query relations grows, with its Overall Acc@0.25 decreasing from 66.4\% on single-relation queries to 53.3\% on three-relation queries. This degradation suggests that independently selected observations become less effective at jointly supporting multiple spatial constraints. In contrast, GEC retrieves relation-specific evidence through graph routing and jointly composes the resulting candidates by enforcing consistent identities for shared instances while favoring coherent cross-view transitions. GEC consequently achieves 66.7\% on three-relation queries, outperforming the variant without the view graph by 13.4 percentage points and demonstrating greater robustness to increasing compositional complexity.

\noindent \textbf{Bridging 2D Observations and 3D Geometric Consistency.}
The ablation results in Table~\ref{tab:ablation} highlight the complementary roles of graph-guided evidence retrieval and consistency-aware chain composition. Removing the view graph reduces ScanQA CIDEr from 98.3 to 84.5, a drop of 13.8 points, suggesting that independently selected observations are less effective than edge-indexed co-visible evidence at supporting fine-grained inter-object reasoning. At the composition stage, removing transition consistency decreases SQA3D Overall EM from 55.9 to 54.3, indicating that projected-scale stability and camera-pose consistency across linked evidence contributes to coherent cross-view context. Together, these results show that GEC retrieves relation-aligned observations through the view graph and composes them into a spatially coherent evidence chain, providing structured visual support for zero-shot 3D reasoning.

\section{Conclusion}
In this paper, we introduce a Graph-Guided Evidence Chain (GEC), an evidence-centric framework for zero-shot 3D understanding. Departing from object-centric per-view matching, GEC reformulates query-aware view selection as compositional evidence grounding of fine-grained inter-object relations. Through a geometric view graph that serves as a visual evidence carrier, GEC organizes relation-wise evidence into a spatially coherent chain that jointly supports all query relations. Experiments across four 3D benchmarks demonstrate the effectiveness of GEC, highlighting the importance of structured evidence organization for zero-shot 3D understanding.

\noindent \textbf{Limitations.} GEC relies on upstream 3D object proposals and dataset-provided camera poses to establish 3D--2D correspondences. Errors in the object proposals, together with potential noise or coordinate misalignment during 3D--2D projection, may affect view-graph construction and evidence chain composition, thereby limiting the final grounding and reasoning performance.

\section*{Acknowledgments}
This work is supported by the National Natural Science Foundation of China (U26A20169, U23B2013 and 62276176).

\bibliography{aaai2027}

\clearpage
\appendix
\section*{Supplementary Material}

\maketitle

\appendix

This supplementary material is organized as follows. Section A presents implementation details of the proposed framework. Section B reports additional experimental results and analyses that further support the findings in the main paper. Section C elaborates on multi-hop connectivity. Section D discusses the limitations and broader impacts of this work.

\section{Additional Implementation Details}
\noindent\textbf{Evaluation Metrics.}
For 3D visual grounding, Acc@$\tau$ denotes the percentage of
queries for which the predicted 3D bounding box achieves an IoU
of at least $\tau$ with the ground-truth box. For multi-target
grounding, F1@$\tau$ computes the F1 score after matching
predicted and ground-truth instances using the 3D IoU threshold
$\tau$. For question answering, EM measures exact agreement
between the normalized predicted and reference answers, while
CIDEr evaluates consensus similarity against multiple reference
answers. We follow the official metrics of the corresponding
benchmarks to enable direct comparison with prior work.

\noindent\textbf{Computing Infrastructure.}
All experiments are conducted on a single NVIDIA H200 NVL GPU with 141 GB of HBM3e memory, running Ubuntu 22.04. All reported inference latency is measured on the same GPU. All reported quantitative results are averaged over three runs.

\noindent\textbf{Inference Framework and Settings.}
All MLLM inference is performed using vLLM. The sampling
temperature and top-$p$ are set to 0.1 and 0.9, respectively,
with the random seed fixed to 42. All other inference parameters
follow the default settings of the framework. For the efficiency
comparison, GEC and SeqVLM use the same MLLM and inference
framework.

\noindent\textbf{View Sampling and Clustering Settings.}
For each ScanNet scene, we sample one RGB frame every
20 frames. For co-visible view clustering, each sampled frame
is represented by concatenating its camera position and
orientation, and DBSCAN is applied in the resulting pose-feature
space. The same sampling and clustering settings are used
across all benchmarks.

\noindent\textbf{Hyperparameter Selection.}
The final hyperparameters are selected based on the overall
performance on the ScanRefer validation set. We conduct limited
manual tuning around commonly used or default settings rather
than an exhaustive hyperparameter sweep.

\noindent\textbf{Prompt Design.}
The prompt templates presented below serve as system prompts
that define the role, reasoning procedure, and output format
for each MLLM operation. At inference time, each system prompt is paired with a lightweight
user prompt that supplies the task-specific textual input, such as
the query, relation, or question, together with the input-view
identifiers and marker information used to associate the highlighted
objects with their corresponding semantic roles. Visual observations
are provided separately through the multimodal input interface.

The text parsing prompt
(Table~\ref{tab:prompt_text_parse}) converts the input query into
structured entities, attributes, and spatial relations. During
node instantiation, the attribute filtering prompt
(Table~\ref{tab:prompt_attribute_filter}) verifies whether the
candidate instances satisfy the parsed object descriptions.
The relation screening prompt
(Table~\ref{tab:prompt_relation_screening}) then determines
whether the edge-indexed views support the corresponding
spatial relations. When multiple candidate chains remain for
a single-output task, the candidate-chain selection prompt
(Table~\ref{tab:prompt_chain_selection}) selects the chain that
best supports the complete query. Finally, for question
answering, the reasoning prompt
(Table~\ref{tab:prompt_3dqa_reasoning}) generates the final
answer from the selected evidence views.

\begingroup

\begin{promptbox}{Prompt Template for Text Parsing}
\textbf{Role \& Task}\\
You are an expert text parser. Convert natural language text
into structured information in JSON format.

\textbullet~~\textbf{1. Parse:}
Decompose the text into entities and spatial relations.\\
\textbullet~~\textbf{2. Identify Target:}
Identify exactly one primary object as the target
(\texttt{is\_target: true}).\\
\textbullet~~\textbf{3. Attributes:}
Keep each adjective strictly associated with its original noun.\\
\textbullet~~\textbf{4. Exclusions:}
Do not create entities for structural primitives such as walls,
floors, or rooms.

\textbf{Output Format (JSON Only)}

\begin{lstlisting}[
  basicstyle=\footnotesize\ttfamily,
  numbers=none,
  xleftmargin=0pt,
  frame=none
]
{
  "entities": [
    {
      "id": 0,
      "phrase": "the [attributes] [category]",
      "category": "raw noun",
      "attributes": ["color"],
      "is_target": true
    }
  ],
  "relations": [
    {
      "subject_id": 0,
      "object_id": 1,
      "predicate": "spatial relation"
    }
  ],
  "debug_reconstruction": "Regenerated sentence"
}
\end{lstlisting}
\end{promptbox}

\captionof{table}{Prompt for parsing natural language queries into structured information.}
\label{tab:prompt_text_parse}
\endgroup

\begingroup

\begin{promptbox}{Prompt Template for Attribute Filtering}
\textbf{Role \& Task}\\
As a visual grounding specialist, your task is to determine
whether each object in the provided view matches the query
description.

\textbullet~~\textbf{1. Attribute Verification:}
Using the given close-up view for each proposal, evaluate
whether the object marked by the circular ID satisfies the
query. Mentally suppress the visual features of the marker.
Use intelligent raycasting to distinguish foreground and
background layers, prioritizing the layer that best aligns
with the query. Apply common-sense semantic matching for
object categories and allow for color variations caused by
lighting conditions.

\textbf{Output Format (JSON Only)}

\begin{lstlisting}[
  basicstyle=\footnotesize\ttfamily,
  numbers=none,
  xleftmargin=0pt,
  frame=none
]
{
  "analysis": [
    {
      "id": 0,
      "perception_summary":
        "ID 0 identifies a countertop; its black granite
         surface is verified despite the tag.",
      "query_target": "black granite countertop",
      "decision": "match"
    },
    {
      "id": 1,
      "perception_summary":
        "ID 1 identifies a brown cabinet, which conflicts
         with the 'black' attribute.",
      "query_target": "black granite countertop",
      "decision": "reject"
    }
  ]
}
\end{lstlisting}
\end{promptbox}

\captionof{table}{Prompt for verifying object attributes during node instantiation.}
\label{tab:prompt_attribute_filter}

\endgroup

\begingroup

\begin{promptbox}{Prompt Template for Relation Screening}
\textbf{Role \& Task}\\
As a multi-view spatial reasoning specialist, your task is to
evaluate co-visible views and determine whether the spatial
relationship between a \textbf{Subject}, identified by a
specific RGB marker, and a \textbf{Reference Object},
identified by another RGB marker, matches the given text query.

\textbf{Operational Logic}\\
\textbullet~~\textbf{1. ID Localization:}
Identify the numeric IDs inside the circular tags strictly
according to the provided RGB tuple definitions for the Subject
and Reference Object. Do not swap their identities.\\
\textbullet~~\textbf{2. Independent One-View Universe:}
Treat each view (\texttt{View0}, \texttt{View1}, etc.) as an
independent visual environment. Do not use evidence from one
view to resolve ambiguities in another.\\
\textbullet~~\textbf{3. 3D Spatial Reasoning:}
Do not rely solely on 2D pixel coordinates. Use occlusion,
perspective, and ground-plane contact to infer 3D spatial
relationships relative to the current camera pose.\\
\textbullet~~\textbf{4. Intelligent Raycasting:}
Analyze the depth hierarchy along the line of sight and select
the object layer, foreground or background, that best matches
the query context.

\textbf{Output Format (JSON Only)}

\begin{lstlisting}[
  basicstyle=\footnotesize\ttfamily,
  numbers=none,
  xleftmargin=0pt,
  frame=none
]
{
  "candidate_views": [
    {
      "subject_id": 0,
      "reference_id": 1,
      "view_groups": ["View0"],
      "analysis":
        "Detailed reasoning about the 3D layout, depth cues,
         camera-relative perspective, and the query.",
      "is_match": true
    }
  ]
}
\end{lstlisting}
\end{promptbox}

\captionof{table}{Prompt for screening spatial relations across edge-indexed views.}
\label{tab:prompt_relation_screening}
\endgroup

\begingroup

\begin{promptbox}{Prompt Template for Candidate-Chain Selection}
\textbf{Role \& Task}\\
You are an evidence-chain selection specialist. Given a
language query and multiple candidate evidence chains, select
the single chain that provides the most complete and reliable
visual support for the query.

\textbf{Input Specification}\\
\textbullet~~\textbf{Query:}
The original language query describing the target object and
its spatial constraints.\\
\textbullet~~\textbf{Candidate Chains:}
Each candidate contains an ordered sequence of evidence views
and the corresponding grounded object assignments.\\
\textbullet~~\textbf{Markers:}
Relevant object instances are identified using colored circular
tags and numeric IDs.

\textbf{Operational Logic}\\
\textbullet~~\textbf{1. Query Consistency:}
Determine whether each candidate chain jointly supports all
objects, attributes, and spatial relations specified by the
query.\\
\textbullet~~\textbf{2. Joint Evidence Evaluation:}
Evaluate the evidence views within each chain as a whole rather
than selecting relations independently.\\
\textbullet~~\textbf{3. Identity Preservation:}
Respect the provided object IDs and grounded assignments. Do
not exchange or reinterpret object identities across chains.\\
\textbullet~~\textbf{4. Candidate Separation:}
Treat each candidate chain independently. Do not combine
evidence views or object assignments from different chains.\\
\textbullet~~\textbf{5. Final Selection:}
Select exactly one candidate chain that most reliably satisfies
the complete query.

\textbf{Output Format (JSON Only)}

\begin{lstlisting}[
  basicstyle=\footnotesize\ttfamily,
  numbers=none,
  xleftmargin=0pt,
  frame=none
]
{
  "candidate_chains": [
    {
      "chain_id": 0,
      "evidence_summary":
        "The evidence views jointly support the target and
         all required spatial relations.",
      "query_consistency": "consistent"
    },
    {
      "chain_id": 1,
      "evidence_summary":
        "One spatial relation is not sufficiently supported
         by the provided evidence views.",
      "query_consistency": "inconsistent"
    }
  ],
  "selected_chain_id": 0,
  "confidence_score": 0.95,
  "reasoning":
    "Chain 0 provides the strongest joint evidence for all
     constraints in the query."
}
\end{lstlisting}
\end{promptbox}

\captionof{table}{Prompt for selecting the final evidence chain from multiple chains.}
\label{tab:prompt_chain_selection}
\endgroup

\begingroup

\begin{promptbox}{Prompt Template for 3D Question Answering}
\textbf{Role \& Task}\\
You are an expert 3D visual question answering specialist.
Your task is to reason about spatial relationships and object
attributes in indoor scenes and provide concise phrase-based
answers.

\textbf{Style Constraint: GT-Style Only (Critical)}\\
The final answer must strictly follow the style of the
ground-truth annotations: \textbf{use short phrases rather
than complete sentences}.\\
\textbullet~~\textbf{Bad:}
``The cabinet is made of dark wood.''\\
\textbullet~~\textbf{Good:}
``dark wood cabinet'' or ``brown wood''

\textbf{Input Specification}\\
\textbullet~~\textbf{Images:}
A multi-view evidence chain jointly supports the query
relations.\\
\textbullet~~\textbf{Markers:}
Objects of interest are highlighted using colored circular
tags.

\textbf{Workflow}\\
\textbullet~~\textbf{1. Visual Scan:}
Locate the objects identified by the colored circular markers.\\
\textbullet~~\textbf{2. Brainstorming:}
Generate five candidate answer phrases.\\
\textbullet~~\textbf{3. Selection:}
Select the most factually accurate and concise candidate.

\textbf{Output Format (JSON Only)}

\begin{lstlisting}[
  basicstyle=\footnotesize\ttfamily,
  numbers=none,
  xleftmargin=0pt,
  frame=none
]
{
  "question_analysis": "Brief interpretation of the query.",
  "candidate_answers": [
    "phrase 1",
    "phrase 2",
    "phrase 3",
    "phrase 4",
    "phrase 5"
  ],
  "best_answer_index": 0,
  "final_answer": "Selected concise GT-style phrase",
  "confidence_score": 0.95,
  "reasoning":
    "Full-sentence explanation of the visual evidence and
     marker localization."
}
\end{lstlisting}
\end{promptbox}

\captionof{table}{Prompt for downstream reasoning in 3D question answering.}
\label{tab:prompt_3dqa_reasoning}
\endgroup

\begin{table*}[t]
  \centering
  \resizebox{\textwidth}{!}{%
  \begin{tabular}{@{}lc cc cc cc cc cc@{}}
    \toprule
    \multirow{2}{*}{Method} & \multirow{2}{*}{Supervision} & ZT w/o D & ZT w/D & \multicolumn{2}{c}{ST w/o D} & \multicolumn{2}{c}{ST w/D} & \multicolumn{2}{c}{MT} & \multicolumn{2}{c}{ALL} \\
    
    \cmidrule(lr){5-6} \cmidrule(lr){7-8} \cmidrule(lr){9-10} \cmidrule(lr){11-12}
    
     & & F1 & F1 & F1@0.25 & F1@0.5 & F1@0.25 & F1@0.5 & F1@0.25 & F1@0.5 & F1@0.25 & F1@0.5 \\
    \midrule
    
    M3DRef-CLIP~\cite{zhang2023multi3drefer} & Fully & 81.8 & 39.4 & 53.5 & 47.8 & 34.6 & 30.6 & 43.6 & 37.9 & 42.8 & 38.4 \\
    Chat-Scene~\cite{huang2024chat} & Fully & 90.3 & 62.6 & \textbf{82.9} & \textbf{75.9} & 49.1 & 44.5 & 45.7 & 41.1 & 57.1 & 52.4 \\
    Video-3D-LLM~\cite{zheng2025video} & Fully & 94.7 & 78.5 & 82.6 & 73.4 & 52.1 & 47.2 & 40.8 & 35.7 & 58.0 & 52.7 \\
    Ross3D~\cite{wang2025ross3d} & Fully & 93.6 & 77.8 & 80.2 & 72.1 & 54.7 & 49.6 & 44.3 & 39.1 & 59.6 & 54.3 \\
    3DRS~\cite{huang2025mllms} & Fully & \textbf{95.6} & \textbf{79.4} & 79.6 & 71.4 & \textbf{57.0} & \textbf{51.3} & 43.0 & 37.8 & \textbf{60.4} & \textbf{54.9} \\
    
    \midrule % <--- 这里添加了分界线，用来区分 Fully 和 Zero-Shot
    
    \textbf{GEC (Ours)} & Zero-Shot & 82.4 & 66.6 & 72.5 & 67.0 & 48.2 & 43.9 & \textbf{52.2} & \textbf{46.5} & 57.0 & 52.5 \\
    
    \bottomrule
  \end{tabular}%
  }
  \caption{Quantitative comparison results on the Multi3DRefer validation set.}
  \label{tab:complex_comparison}
\end{table*}

\section{Additional Experimental Results}

\subsection{Detailed Main Results}
This subsection provides the complete results omitted from the
main paper, including all Multi3DRefer data splits, the full set
of ScanQA evaluation metrics, and the category-wise results on
SQA3D.

\noindent\textbf{Multi3DRefer.}
% Multi3DRefer 各子集的完整实验结果与分析
Table~\ref{tab:complex_comparison} reports the complete results
across the ZT w/o D, ZT w/D, ST w/o D, ST w/D, MT, and ALL
splits. GEC shows its strongest advantage on the challenging
MT split, achieving F1@0.25 and F1@0.5 scores of 52.2 and
46.5, respectively. These results exceed the best fully
supervised counterparts by 6.5 and 5.4 points. On the ALL
split, GEC obtains 57.0 F1@0.25 and 52.5 F1@0.5, remaining
competitive with fully supervised methods. The particularly
strong performance on MT demonstrates the effectiveness of
retaining representative evidence chains for multiple valid
grounding paths.

\noindent\textbf{ScanQA.}
As shown in Table~\ref{tab:scanqa_sqa3d_results}, GEC achieves
98.3 CIDEr, 15.4 BLEU-4, 18.9 METEOR, 45.0 ROUGE-L, and
29.6 EM. Compared with SpatialPrompting, the strongest
zero-shot baseline, GEC improves these metrics by 10.6, 4.5,
2.0, 1.6, and 2.3 points, respectively. The consistent gains across both generation-based and
exact-match metrics indicate that the structured evidence
chains provide more reliable visual support for answer
generation.

\noindent\textbf{SQA3D.}
Table~\ref{tab:scanqa_sqa3d_results} further reports the
category-wise results on SQA3D. GEC achieves an Overall EM of
55.9, outperforming SpatialPrompting by 3.2 points. The largest improvements are observed on the ``What'' and
``Which'' categories, where GEC reaches 56.9 and 44.9 EM,
corresponding to gains of 8.2 and 11.3 points, respectively.
These results indicate that GEC is particularly effective for
questions requiring object identification and referential
disambiguation.

\subsection{Backbone-Controlled Baseline Comparison}

As shown in Table~\ref{tab:backbone_controlled}, to examine
the effectiveness of GEC independently of the underlying
MLLM backbone, we re-evaluate SeqVLM and SPAZER on
ScanRefer and SpatialPrompting on ScanQA using the same
Qwen3-VL-32B backbone as GEC.

\begin{table}[t]
    \centering
    \small
    \setlength{\tabcolsep}{6pt}
    \begin{tabular}{lcc}
        \toprule
        Method & ScanRefer & ScanQA \\
        & Acc@0.25 & CIDEr \\
        \midrule
        SeqVLM           & 54.8 & -- \\
        SPAZER           & 56.7 & -- \\
        SpatialPrompting & --   & 85.8 \\
        \midrule
        GEC (Ours)       & \textbf{59.1} & \textbf{98.3} \\
        \bottomrule
    \end{tabular}
    \caption{Backbone-controlled comparison on ScanRefer
    and ScanQA.}
    \label{tab:backbone_controlled}
\end{table}

Under the same MLLM backbone, GEC outperforms SeqVLM
and SPAZER by 4.3 and 2.4 points in ScanRefer Acc@0.25,
respectively, and SpatialPrompting by 12.5 CIDEr points
on ScanQA.

\subsection{Ablation of Transition Consistency}

As shown in Table~\ref{tab:transition_ablation}, to further
investigate the contribution of transition consistency, we
separately remove the projected-scale consistency term
$g_{\mathrm{sc}}$ and the camera-pose consistency term
$g_{\mathrm{po}}$ defined in Eqs.~(7)--(8), while retaining
the object identity constraint.

\begin{table}[t]
    \centering
    \small
    \setlength{\tabcolsep}{4pt}
    \begin{tabular}{lccc}
        \toprule
        Variant & ScanRefer & ScanQA & SQA3D \\
        & Acc@0.25 & CIDEr & EM \\
        \midrule
        Full GEC
            & \textbf{59.1}
            & \textbf{98.3}
            & \textbf{55.9} \\
        w/o $g_{\mathrm{sc}}$
            & 59.0 & 97.5 & 55.4 \\
        w/o $g_{\mathrm{po}}$
            & 58.9 & 97.8 & 55.1 \\
        w/o both
            & 58.8 & 96.5 & 54.3 \\
        \bottomrule
    \end{tabular}
    \caption{Component-wise ablation of projected-scale
    consistency and camera-pose consistency.}
    \label{tab:transition_ablation}
\end{table}

Removing either consistency term reduces performance
across all three benchmarks. Specifically, removing
$g_{\mathrm{sc}}$ has a larger impact on ScanQA, whereas
removing $g_{\mathrm{po}}$ leads to larger decreases on
ScanRefer and SQA3D.

\subsection{Compositional Complexity Analysis}

\begin{figure}[t]
    \centering
    \begin{minipage}[t]{0.48\columnwidth}
        \centering
        \includegraphics[width=\linewidth]{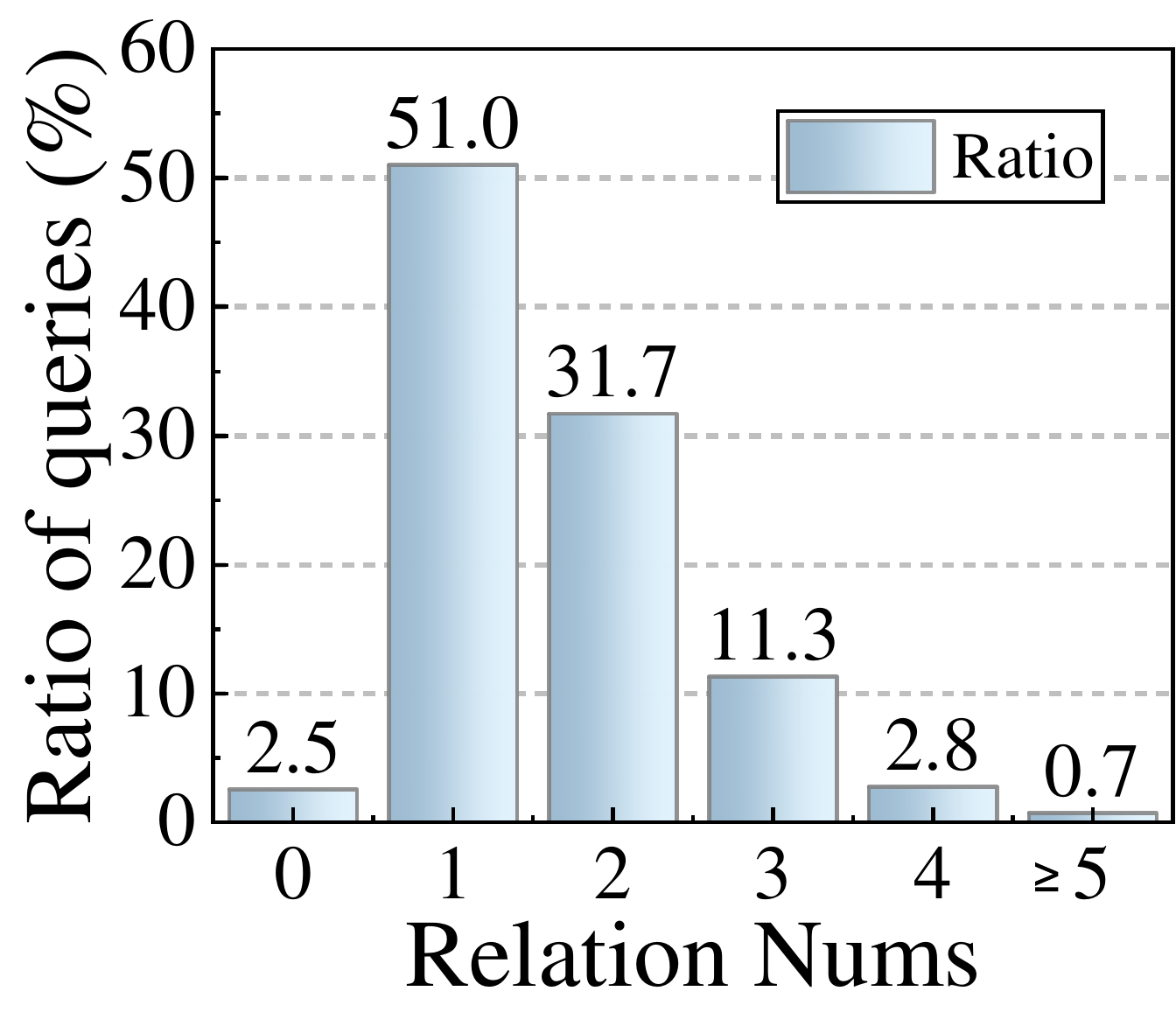}
        \small (a) Query distribution across relation counts
    \end{minipage}
    \hfill
    \begin{minipage}[t]{0.48\columnwidth}
        \centering
        \includegraphics[width=\linewidth]{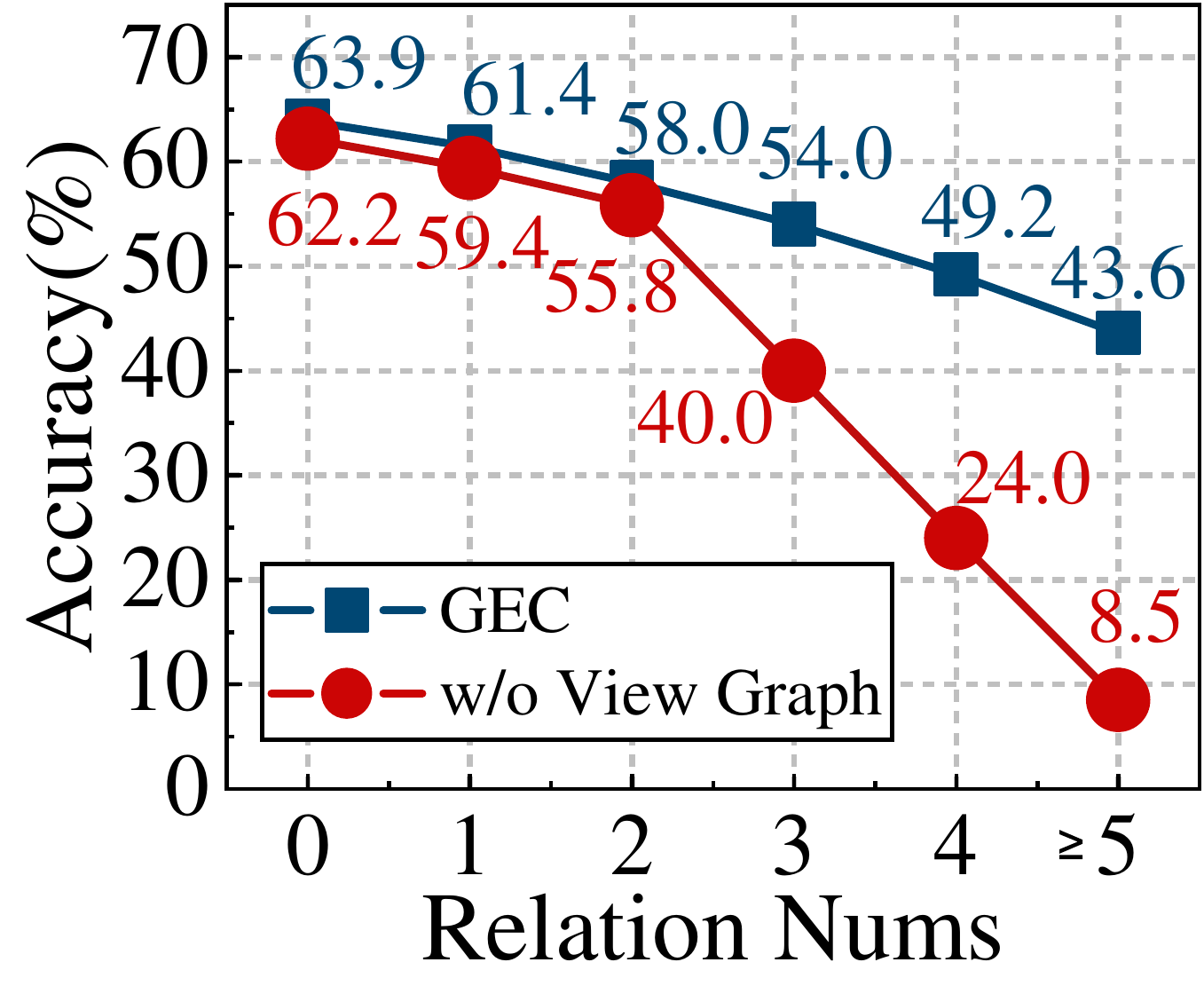}
        \small (b) Performance across relation counts
    \end{minipage}
    \caption{Performance across compositional complexity
    levels on the full ScanRefer validation set.
    GEC exhibits greater robustness to increasing relation
    counts than the variant without the view graph.
    Results are reported using Overall Acc@0.25.}
    \label{fig:complexity_full}
\end{figure}

To further evaluate the robustness of GEC to increasing
compositional complexity, we extend the analysis in the
main paper from 250 randomly sampled queries to the
full ScanRefer validation set of 9,508 queries.
Figure~\ref{fig:complexity_full} presents the query
distribution and grounding performance across different
numbers of spatial relations.

As the number of relations increases, the performance gap
between GEC and the variant without the view graph
progressively widens. Specifically, GEC outperforms this
variant by 14.0, 25.2, and 35.1 percentage points on
queries containing three, four, and at least five
relations, respectively. These results further demonstrate the effectiveness of graph-guided evidence grounding in supporting complex
compositional reasoning.

\subsection{Cross-Dataset Evaluation}

As shown in Table~\ref{tab:cross_dataset}, we further evaluate
GEC on MMScan against the published EmbodiedScan baseline
to examine its generalization beyond the four benchmarks
in the main paper, all of which are built upon ScanNet.
In the evaluated MMScan data, 64.19\% of the queries
originate from non-ScanNet scenes.

\begin{table}[t]
    \centering
    \small
    \setlength{\tabcolsep}{8pt}
    \begin{tabular}{lcc}
        \toprule
        Method & AP@0.25 & AR@0.25 \\
        \midrule
        EmbodiedScan & 10.5 & 47.2 \\
        GEC (Ours)   & \textbf{12.6} & \textbf{54.3} \\
        \bottomrule
    \end{tabular}
    \caption{Cross-dataset evaluation on MMScan.}
    \label{tab:cross_dataset}
\end{table}

GEC achieves 12.6 AP@0.25 and 54.3 AR@0.25, outperforming
EmbodiedScan by 2.1 and 7.1 points, respectively.
These results provide additional evidence for the
cross-dataset generalization capability of GEC.

% \subsection{Influence of Core MLLMs}

% \begin{table}[htbp]
%   \centering
%   % \small
%   % \renewcommand{\arraystretch}{1.0}
%   % \setlength{\tabcolsep}{5pt}
%   % \setlength{\aboverulesep}{0pt}
%   % \setlength{\belowrulesep}{2pt}

%   \begin{tabular}{lcc}
%     \toprule
%     MLLM & GEC &  Baseline  \\
%     \midrule
%     Qwen3-VL-32B~\cite{bai2025qwen3}
%     & \textbf{98.3} & \textbf{84.5} \\
%     Qwen3-VL-8B~\cite{bai2025qwen3}
%     & 85.0 & 65.9 \\
%     LLaVA-OV-7B~\cite{li2024llava}
%     & 67.2 & 55.7 \\
%     \bottomrule
%   \end{tabular}

%   \caption{Performance comparison using different core MLLMs on ScanQA.
% CIDEr is reported. The object-centric baseline corresponds to
% the variant without the view graph, with all other components
% and inference settings kept unchanged.}
%   \label{tab:mllm_comparison}
% \end{table}

% As shown in Table~\ref{tab:mllm_comparison}, stronger MLLMs
% generally improve the performance of both GEC and the
% object-centric baseline. More importantly, GEC consistently
% outperforms the corresponding baseline across all three MLLMs,
% with CIDEr gains of 13.8, 19.1, and 11.5, respectively.
% Notably, GEC with Qwen3-VL-8B achieves a CIDEr score of
% 85.0, slightly surpassing the 32B-based object-centric baseline
% at 84.5. These results indicate that structured evidence
% organization remains effective across different MLLM capacities
% and can partially compensate for reduced model scale.
\begin{figure}[tb]
  \centering
  \includegraphics[width=\linewidth]{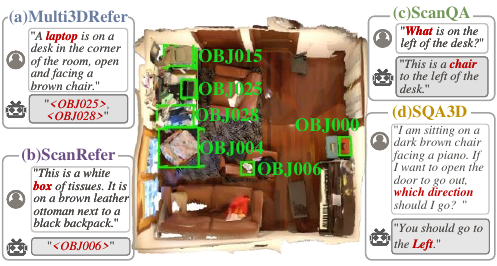}
  \caption{Qualitative results across diverse 3D tasks.
  GEC achieves accurate target localization on Multi3DRefer
  and ScanRefer, and demonstrates precise spatial reasoning
  on ScanQA and SQA3D.}
  \label{fig:qualitative_results}
\end{figure}

\subsection{Qualitative Results}

% \begin{figure}[t]
%   \centering
%   \includegraphics[width=\linewidth]{fig7.jpg}
%   \caption{Qualitative results across diverse 3D tasks.
%   GEC achieves accurate target localization on Multi3DRefer
%   and ScanRefer, and demonstrates precise spatial reasoning
%   on ScanQA and SQA3D.}
%   \label{fig:qualitative_results}
% \end{figure}
% 可视化图片及对应文字分析
Figure~\ref{fig:qualitative_results} presents qualitative results
across four 3D understanding benchmarks. On Multi3DRefer,
GEC retrieves two valid laptop instances
(\texttt{<OBJ025>} and \texttt{<OBJ028>}) that satisfy the
specified spatial constraints. On ScanRefer, GEC accurately
localizes the white tissue box (\texttt{<OBJ006>}) by using
its relations to the brown leather ottoman and black backpack.
For ScanQA, the framework correctly answers ``chair'' when
asked about the region to the left of the desk. On SQA3D,
given that the agent is seated on a dark brown chair and facing
a piano, GEC correctly determines that the target door is on
the ``left''.

\begin{figure}[!t]
  \centering
  \includegraphics[width=\columnwidth]{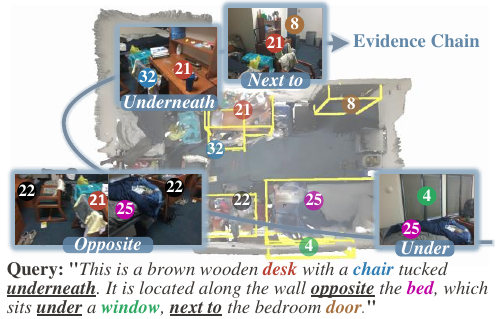}
  \caption{Qualitative performance of our GEC framework on a complex query.
   By constructing a spatially coherent evidence chain over the view graph, our model progressively verifies nested spatial relations, enabling precise 3D target localization.}
  \label{fig:example3}
\end{figure}

Figure~\ref{fig:example3} illustrates GEC's ability to handle
compositional queries in cluttered scenes. Rather than reasoning
over isolated object-centric observations, GEC retrieves
relation-specific co-visible views and composes them into a
spatially coherent evidence chain. When two relevant instances
are not directly co-visible, the multi-hop extension connects
their observations through intermediate nodes, with each hop
grounded in edge-indexed co-visible observations. By progressively
verifying the relations along the resulting chain, GEC resolves
referential ambiguities and accurately localizes the target object.

\begin{table*}[tb]
  \centering
  \scriptsize
  \setlength{\tabcolsep}{2pt}
  \renewcommand{\arraystretch}{1.1}
  \resizebox{\linewidth}{!}{
  \begin{tabular}{l c ccccc ccccccc}
    \toprule
    \multirow{2}{*}{Method} & \multirow{2}{*}{Supervision}
    & \multicolumn{5}{c}{ScanQA}
    & \multicolumn{7}{c}{SQA3D} \\
    \cmidrule(lr){3-7} \cmidrule(lr){8-14}
    & & CIDEr & BLEU-4 & METEOR & ROUGE-L & EM
    & What & Is & How & Can & Which & Other & Overall \\
    \midrule

    ScanQA~\cite{azuma2022scanqa}
    & Fully & 64.9 & 10.1 & 13.1 & 33.3 & 21.1
    & - & - & - & - & - & - & - \\

    SQA3D~\cite{ma2022sqa3d}
    & Fully & - & - & - & - & -
    & 31.6 & 63.8 & 46.0 & 69.5 & 43.9 & 45.3 & 46.6 \\

    Chat-Scene~\cite{huang2024chat}
    & Fully & 87.7 & 14.3 & 18.0 & 41.6 & 21.6
    & 45.4 & 67.0 & 52.0 & 69.5 & 49.9 & 55.0 & 54.6 \\

    Video-3D-LLM~\cite{zheng2025video}
    & Fully & 102.1 & 16.2 & 19.8 & 49.0 & 30.1
    & 51.1 & 72.4 & 55.5 & 69.8 & 51.3 & 56.0 & 58.6 \\

    Ross3D~\cite{wang2025ross3d}
    & Fully & 107.0 & 17.9 & 20.9 & 50.7 & 30.8
    & 56.0 & 79.8 & 60.6 & 70.4 & 55.3 & 60.1 & 63.0 \\

    3DRS~\cite{huang2025mllms}
    & Fully & 104.8 & 17.2 & 20.5 & 49.8 & 30.3
    & 54.4 & 75.2 & 57.0 & 72.2 & 49.9 & 59.0 & 60.6 \\

    \midrule

    Agent3D-Zero~\cite{zhang2024agent3d}
    & Zero-Shot & 71.8 & 4.4 & 16.0 & 37.0 & 17.5
    & - & - & - & - & - & - & - \\

    SpatialPrompting~\cite{taguchi2025spatialprompting}
    & Zero-Shot & 87.7 & 10.9 & 16.9 & 43.4 & 27.3
    & 48.7 & 64.3 & \textbf{53.6} & 58.9 & 33.6 & \textbf{55.3} & 52.7 \\

    \textbf{GEC (Ours)}
    & Zero-Shot & \textbf{98.3} & \textbf{15.4} & \textbf{18.9} & \textbf{45.0} & \textbf{29.6}
    & \textbf{56.9} & \textbf{64.4} & 49.5 & \textbf{59.3} & \textbf{44.9} & 51.7 & \textbf{55.9} \\

    \bottomrule
  \end{tabular}
  }
  \caption{Quantitative comparison results on the ScanQA validation set and SQA3D test set.}
  \label{tab:scanqa_sqa3d_results}
\end{table*}

\begin{figure*}[!t]
  \centering
  \includegraphics[width=\textwidth]{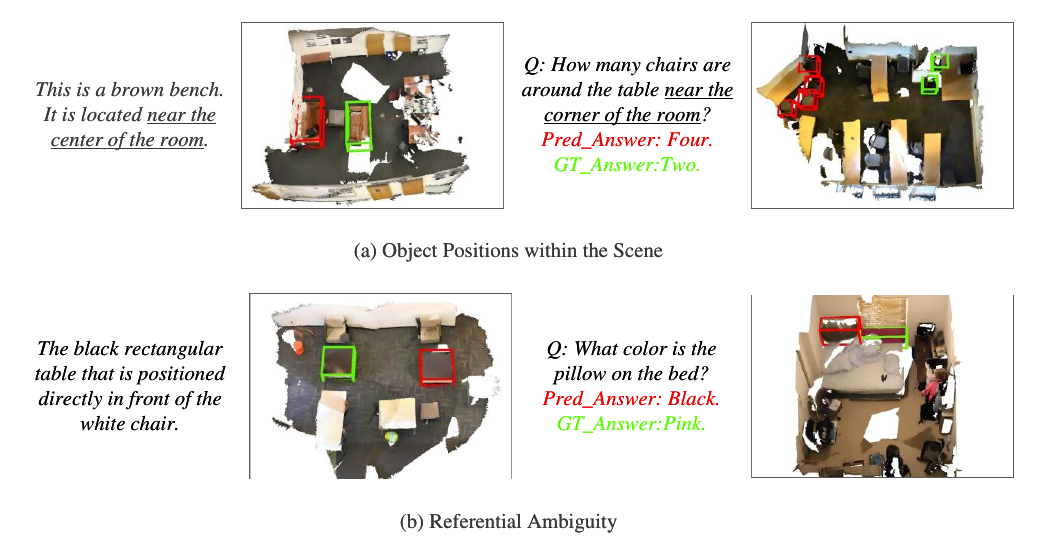}
  \caption{Typical failure cases of GEC.
  Predictions and ground-truth annotations are shown in red and
  green, respectively.
  (a) Failures occur when the query requires understanding an
  object's position within the overall scene.
  (b) Referential ambiguity occurs when multiple objects or
  answers can reasonably satisfy the same query.}
  \label{fig:failure_cases}
\end{figure*}

\section{Additional Details on Multi-Hop Connectivity}
Direct edges indexing co-visible observations remain the primary carriers of relation evidence. For a query relation whose matched endpoint instances are not jointly visible in any input view, occlusion or limited view coverage may leave the corresponding node pair without a direct edge. In this case, graph routing searches for a valid path between the two endpoints through intermediate nodes already contained in the view graph. The observations indexed by the constituent edges are collected, with every hop supported by a view in which the corresponding adjacent instances are co-visible. The resulting path therefore bridges the visibility gap while preserving observation-level grounding throughout the route. It is subsequently handled by the same relation-screening and evidence-composition procedures. Importantly, multi-hop connectivity neither introduces additional edge types nor infers the queried relation through transitivity. It only exposes existing edge-indexed observations when direct co-visibility is unavailable, leaving the graph construction and edge definition unchanged.
% Edges indexing directly co-visible observations remain the primary carriers of relation evidence. Occlusion or limited view coverage may prevent two matched instances from being jointly visible in any input view, leaving the corresponding node pair without a direct edge. In such cases, available graph paths through intermediate nodes provide indirect connectivity, while every hop remains grounded in edge-indexed co-visible observations. This construction reuses the existing graph structure without altering the definition of its edges.

% Restricting evidence retrieval to direct edges reduces ScanRefer Acc@0.25 from 59.1 to 56.6, Multi3DRefer F1@0.25 from 57.0 to 55.8, ScanQA CIDEr from 98.3 to 93.1, and SQA3D Overall EM from 55.9 to 52.2. These consistent drops indicate that the indirect connectivity provided by the view graph broadens evidence coverage, with larger benefits on ScanQA and SQA3D.

\section{Limitations and Broader Impact}

\subsection{Failure Analysis}

The failure cases of GEC mainly fall into three categories:
detection-related errors, limitations in understanding object
positions within the overall scene, and referential ambiguity.
Following prior zero-shot 3D understanding methods, GEC adopts
a detect-then-select paradigm, making detection-related errors
difficult to avoid. Future work will explore methods that enable
the model to directly produce localization results. The
remaining two types of failure cases are illustrated in
Figure~\ref{fig:failure_cases}.

GEC remains limited when a query depends on an object's position
within the overall scene. Grounding expressions such as ``the
brown bench near the center of the room'' require locating the
target with respect to the overall room layout rather than
relying only on inter-object relations. Similarly, answering
questions such as ``How many chairs are around the table near
the corner of the room?'' requires first identifying the
referenced table from its position in the room and then
reasoning about the surrounding chairs. Future work will explore explicitly modeling room layouts and object positions within them to better support such queries.

Referential ambiguity may also cause evaluation mismatches. In
some samples, multiple object instances or answers may
reasonably satisfy the same query, although the benchmark
provides only one annotated target or reference answer.
Consequently, a semantically valid prediction may still be
evaluated as incorrect. Developing higher-quality 3D language
datasets that reduce or explicitly annotate such ambiguity
remains a critical challenge for future research.

\subsection{Broader Impact}

This work aims to improve zero-shot 3D understanding by introducing a more structured evidence grounding framework. It may benefit applications such as embodied perception, robotics, and human-machine interaction, where interpretable spatial reasoning is important. At the same time, like other multimodal systems, the proposed method may inherit biases from pretrained models and data, and may produce incorrect reasoning in complex real-world scenes. Therefore, it should be deployed with appropriate human oversight, especially in safety-critical or privacy-sensitive scenarios.

% \bibliography{aaai2027}

% \end{document}

\end{document}